\documentclass{article}

\PassOptionsToPackage{numbers, sort&compress}{natbib}

\usepackage[main, final]{neurips_2026}

\usepackage[utf8]{inputenc}
\usepackage[T1]{fontenc}
\usepackage{hyperref}
\usepackage{url}
\usepackage{booktabs}
\usepackage{amsmath, amsfonts, amssymb, amsthm}
\usepackage{nicefrac}
\usepackage{microtype}
\usepackage{xcolor}
\usepackage{graphicx}
\usepackage{algorithm,algpseudocode}
\usepackage{enumitem}
\usepackage{multirow}
\usepackage{makecell}

\theoremstyle{plain}
\newtheorem{theorem}{Proposition}
\newtheorem{proposition}[theorem]{Proposition}

\theoremstyle{remark}

\newcommand{\R}{\mathbb{R}}
\newcommand{\E}{\mathbb{E}}
\newcommand{\KL}{D_{\mathrm{KL}}}

\newcommand{\tmu}{\tilde\mu}
\newcommand{\hatmu}{\hat{\tilde\mu}}

\newcommand{\X}{\mathcal{X}}
\newcommand{\V}{\mathcal{V}}

\newcommand{\ourmethod}{\textsc{oms}}

\title{Order-Marginalized Scoring for Any-Order Autoregressive Models}

\author{%
  Arthur Deng\thanks{Correspondence to \texttt{lxdeng@stanford.edu}.} \qquad Sebastian Thrun\\
  Department of Computer Science\\
  Stanford University\\
}

\begin{document}

\maketitle
\setcounter{footnote}{0}

\begin{abstract}
Any-order autoregressive models are trained under an objective that is symmetric over decoding orders, but at sampling time a single order must be committed to. A common task with such models is to evaluate the log-probability of a candidate sequence. We show that this evaluation depends substantially on the decoding order used to compute it: for a model trained on a synthetic grammar, different orders yield different most-likely completions; for a model pre-trained on \mbox{OpenWebText}, different orders rank the same candidates differently on most inputs. We characterize this phenomenon and propose Order-Marginalized Scoring (\ourmethod{}), a simple Monte Carlo estimator of the per-order log-probability averaged over decoding orders. We use it in two algorithms: a reranker over a fixed candidate pool, and a stochastic best-of-$N$ decoder. \ourmethod{} helps on two structurally order-agnostic tasks:
on Sudoku puzzles with 28 given digits, we show that \ourmethod{} improves exact-match accuracy from $67\%$ with single-order scoring to $85\%$;
on a zero-shot protein-stability benchmark, \ourmethod{} improves the Spearman correlation between log-probability scores and experimental folding stabilities for 335 out of 337 wild-type proteins. On text infilling, however, \ourmethod{} does not improve accuracy over reranking with a single random order. These results suggest that \ourmethod{} is a useful alternative to per-order scoring for order-agnostic tasks where log-likelihood tracks the quantity of interest.\footnote{Code is available at \url{https://github.com/LDeng0205/order-marginalized-scoring}.}
\end{abstract}

\section{Introduction}\label{sec:intro}

Any-order autoregressive models (\mbox{AO-ARMs}) generalize the canonical left-to-right factorization of autoregressive sequence models by training a single network on every conditional $p( \cdot \mid x_S)$ for any subset $S$ of revealed positions \citep{hoogeboom2022ardm,sahoo2024mdlm}. This flexibility is useful for tasks like Sudoku completion, fixed-backbone protein sequence design, and text infilling, where no single decoding order is canonical \citep{dauparas2022proteinmpnn,kim2025train}. The any-order training objective averages the per-order log-likelihood \mbox{$\log p_\sigma(x)=\sum_t\log p(x_{\sigma(t)}\mid x_{\sigma(<t)})$} over a uniform distribution on decoding orders $\sigma$. At inference time, the model is queried under a \emph{single} order, and a growing line of work studies how to choose this order adaptively \citep{chang2022maskgit,kim2025train,besnier2025halton,jazbec2025policies,hong2026upo}. \mbox{AO-ARMs} are in turn generalized by masked diffusion models \citep[MDMs;][]{austin2021d3pm,sahoo2024mdlm}, which can decode several positions per step and reduce to \mbox{AO-ARMs} when they decode one \citep{xiong2026proteinguide}; we study this one-position setting throughout (\S\ref{sec:setup}).

In this paper, we show that the choice of decoding order matters not only during sampling but also when \emph{scoring} the log-probability of a generated sequence. Scoring a candidate sequence under a learned model is a basic operation in many downstream tasks. For example, the log-probability of a protein sequence under a fixed-backbone inverse-folding model is a standard ``zero-shot'' predictor for protein thermostability~\citep{dauparas2022proteinmpnn,dieckhaus2024transfer,deng2025predicting}. One might think that the choice of $\sigma$ used for scoring would be unimportant since the training objective of the model incorporates order-invariance. We find that this is not the case in practice for a model trained on a synthetic grammar and a model pre-trained on \mbox{OpenWebText} \citep[][]{sahoo2024mdlm}. Consequently, the sequence with the highest log-probability under a decoding order, which we call the ``per-order argmax'', differs across decoding orders. Scoring under a single random $\sigma$ is a noisy proxy for the model's actual belief about a candidate, and rerankers built on this proxy can be far from optimal.

We propose order-marginalized scoring (\ourmethod{}), a simple Monte Carlo (MC) estimator of \mbox{$\tmu(x):=\E_\sigma[\log p_\sigma(x)]$}, the average per-order log-likelihood. We use \ourmethod{} as the scoring rule in two algorithms. The first, \mbox{\ourmethod{}-rerank}, picks the highest-$\tmu$ candidate from an externally generated pool. The second, \mbox{\ourmethod{}-bon} (for best-of-N), generates the pool itself by combining an adaptive position selector from~\citet{kim2025train} with stochastic token sampling, then applies \mbox{\ourmethod{}-rerank}.

We find that \ourmethod{} improves Sudoku completion accuracy and zero-shot protein-stability prediction, two tasks where the model's log-likelihood tracks the quantity of interest. Both of these problems are structurally independent of decoding orders, which makes an order-free scoring target natural. On text infilling, however, \ourmethod{} does not improve accuracy over reranking with a single random order, even though reranking by log-probability itself helps there. The benefit of averaging over orders is thus problem-dependent; characterizing when it helps remains an important open question beyond the scope of this work.

\paragraph{Contributions.}
\begin{enumerate}[leftmargin=*,topsep=0pt]
\item \textbf{Phenomenon.} On a synthetic probabilistic context-free grammar (PCFG) dataset and on a published 170M-parameter MDM checkpoint trained on web data, we document that different decoding orders produce different argmaxes on most prompts, and that finite candidate pools are reranked differently under different orders. Proposition~\ref{thm:argmax} shows that per-order argmaxes can differ in arbitrarily many positions, while the log-probability disagreement is arbitrarily small but positive.
\item \textbf{Method.} We characterize $\tmu$ as the log-density, up to an additive constant, of the unique reverse Kullback--Leibler (KL) barycenter of the per-order family $\{p_\sigma\}_\sigma$ (Proposition~\ref{thm:lop}), and bound the number of MC samples needed for accurate estimation (Proposition~\ref{prop:mc}). We propose two algorithms, \mbox{\ourmethod{}-rerank} (Algorithm~\ref{alg:tmu}) and \mbox{\ourmethod{}-bon} (Algorithm~\ref{alg:bon}), that target $\tmu$ at decoding time.
\item \textbf{Experiments.} On the PCFG, reranking the candidate pool by model log-probability closes most of the gap between the per-order baseline and the oracle upper bound. On Sudoku, \mbox{\ourmethod{}-bon} substantially improves over the strongest single-order baseline at all hint counts considered. On the \mbox{Megascale} protein-stability benchmark with \mbox{ProteinMPNN}, \mbox{\ourmethod{}-rerank} with orders shared across a wild type's mutants improves Spearman correlation between log-probability and experimental folding stability over a single shared order. On text infilling with \mbox{MDLM-OWT}, \mbox{\ourmethod{}-rerank} does not improve F1 over reranking under a single random order, suggesting that the benefit of averaging over orders is problem-dependent.
\end{enumerate}

\section{Related work}\label{sec:related}

\paragraph{Any-order autoregressive models and decoding orders.}
\mbox{AO-ARMs} \citep{uria2014nade} train one network on the conditionals of every decoding order, and \citet{hoogeboom2022ardm} showed that they share their training objective with absorbing-state masked diffusion \citep{austin2021d3pm} under a uniform single-token unmasking schedule. Under a masking noise process, the training objectives and sampling distributions of masked diffusion and flow-matching models are equivalent to those of \mbox{AO-ARMs} \citep[][]{xiong2026proteinguide}. Prior heuristics for choosing which positions to unmask next include \mbox{MaskGIT}-style confidence picking~\citep{chang2022maskgit}, top-prob and its top-prob-margin refinement~\citep{kim2025train}, and quasi-random Halton schedules~\citep{besnier2025halton}; learned schedulers instead train reinforcement learning policies to select positions~\citep{jazbec2025policies,hong2026upo}. \citet{wang2025med} observe that entropy-based any-order decoding often underperforms left-to-right (L2R) decoding on math and code tasks. Our work targets a different question: rather than asking which order to sample a sequence from, we ask how to score the log-probability of a candidate sequence in a way that does not depend on a single order.

\paragraph{Post-hoc scoring.}
Several recent papers also study post-hoc scoring for samples from masked diffusion models. \citet{chen2025decoding} score candidate trajectories by a denoising-entropy criterion. \citet{liu2026order} jointly search over the decoding order and tokens to maximize a likelihood-based score of the denoising actions along each trajectory. \citet{lee2025lookahead} and \citet{yang2026infogain} use sequence-level lookahead and information gain over future masks, respectively. \citet{wei2026soar} switch between beam search and parallel decoding based on confidence, and \citet{wu2026stability} score unmasking decisions by the inter-step KL stability of the model's predictions. These methods score a single trajectory or candidate, by its likelihood or by heuristic measures of uncertainty or stability, to generate better samples. Our scoring rule is different in kind: we score candidates by the order-marginalized log-likelihood $\tmu$, whose negative expectation is the any-order training objective, which MDMs share under a masking noise process.

\citet{nie2025llada} pick multiple-choice answers by Monte Carlo estimates of a sequence's log-likelihood averaged over different orders, an estimator they adopt for its lower variance. \mbox{\ourmethod{}-rerank} targets the same quantity; we compare it with single-order scoring, analyze why it can do better, and use it inside best-of-$N$ decoding.

\section{Phenomenon: per-order argmaxes and rankings disagree}\label{sec:phenomenon}

\subsection{Setup and notation}\label{sec:setup}

Let $x\in\V^T$ be a sequence of length $T$ over a vocabulary $\V$, and let $\mathfrak{S}_T$ denote the set of $T!$ permutations of $[T]$. We write $\sigma\in\mathfrak{S}_T$ for a \emph{decoding order} (also called an \emph{unmasking order}), and $\Delta(\V):=\{p\in\R_{\ge 0}^{|\V|}:\sum_{v\in\V}p(v)=1\}$ for the probability simplex over the vocabulary. Both \mbox{AO-ARMs} and absorbing-state MDMs parameterize a single shared family of conditionals
\begin{equation}
p_\theta(\cdot\mid x_S)\in\Delta(\V),\qquad S\subseteq[T],\ x_S\in\V^{|S|},
\label{eq:cond}
\end{equation}
which predict a distribution over the next token given any subset $S$ of revealed positions and their values $x_S$. We assume these conditionals are strictly positive, as for softmax outputs.
Because the same network is queried for every $S$, both model classes induce a family of \emph{order-conditional} joint distributions: for $\sigma\in\mathfrak{S}_T$, writing $\sigma(<t):=\{\sigma(0),\dots,\sigma(t-1)\}$ for the prefix already revealed at step $t$ (with $\sigma(<0)=\emptyset$),
\begin{equation}
\log p_\sigma(x) \;=\; \sum_{t=0}^{T-1}\log p_\theta\!\left(x_{\sigma(t)}\mid x_{\sigma(<t)}\right).
\label{eq:po-sigma}
\end{equation}
Define the \emph{order-marginalized log-likelihood} and the \emph{per-example order disagreement}:
\begin{equation}
\tmu(x) := \E_{\sigma\sim\mathrm{Unif}(\mathfrak S_T)}[\log p_\sigma(x)],
\qquad
\varepsilon(x) := \sup_{\sigma\in\mathfrak S_T}\bigl|\log p_\sigma(x)-\tmu(x)\bigr|.
\label{eq:tmu-eps}
\end{equation}
We also define the \emph{global} per-order disagreement $\varepsilon := \sup_{x\in\V^T}\varepsilon(x)$. The any-order training objective of \mbox{AO-ARMs} \citep{uria2014nade,hoogeboom2022ardm} is $\E_{x\sim p_{\mathrm{data}}}[-\tmu(x)]$, an expectation of the per-order negative log-likelihood under a uniform distribution over decoding orders $\sigma\in\mathfrak S_T$.
We call the model \emph{well-specified} when the conditionals~\eqref{eq:cond} are those of a single joint distribution; equivalently, $\varepsilon=0$.
Under a masking noise process and for a denoiser that does not condition on the time step, MDM training objectives reduce to~\mbox{$\E_{x\sim p_{\mathrm{data}}}[-\tmu(x)]$} for suitable time weightings, and exact MDM sampling is \mbox{AO-ARM} decoding in a uniformly random order \citep{xiong2026proteinguide}. We treat MDMs throughout as samplers that unmask one position per step; under this convention an MDM run with a fixed order $\sigma$ is exactly the \mbox{AO-ARM} defined by Equation~\eqref{eq:po-sigma}. In Appendix~\ref{app:parallel}, we provide initial sketches that generalize this formulation to block decoding.

\subsection{PCFG: per-order modes can disagree}\label{sec:phenomenon:pcfg}

We first study the phenomenon in a synthetic setting where the data distribution is known in closed form. We define a topic-mixture Probabilistic Context-Free Grammar (PCFG) chosen so that the data mode is computable in closed form, and train a small MDM on it to convergence (Appendix~\ref{app:repro}). To diagnose order dependence, we search for the most likely sequence for a given unmasking order on a prompt (prefix). For a fixed prompt, we compare the ``per-order argmax'' sequence under different decoding orders, identified using beam search (Appendix~\ref{app:beam}). We ask two questions: (1) how many distinct per-order argmaxes are produced by different decoding orders, and (2) how often the per-order argmaxes recover the closed-form data mode.

\begin{figure}[t]
\centering
\includegraphics[width=0.95\linewidth]{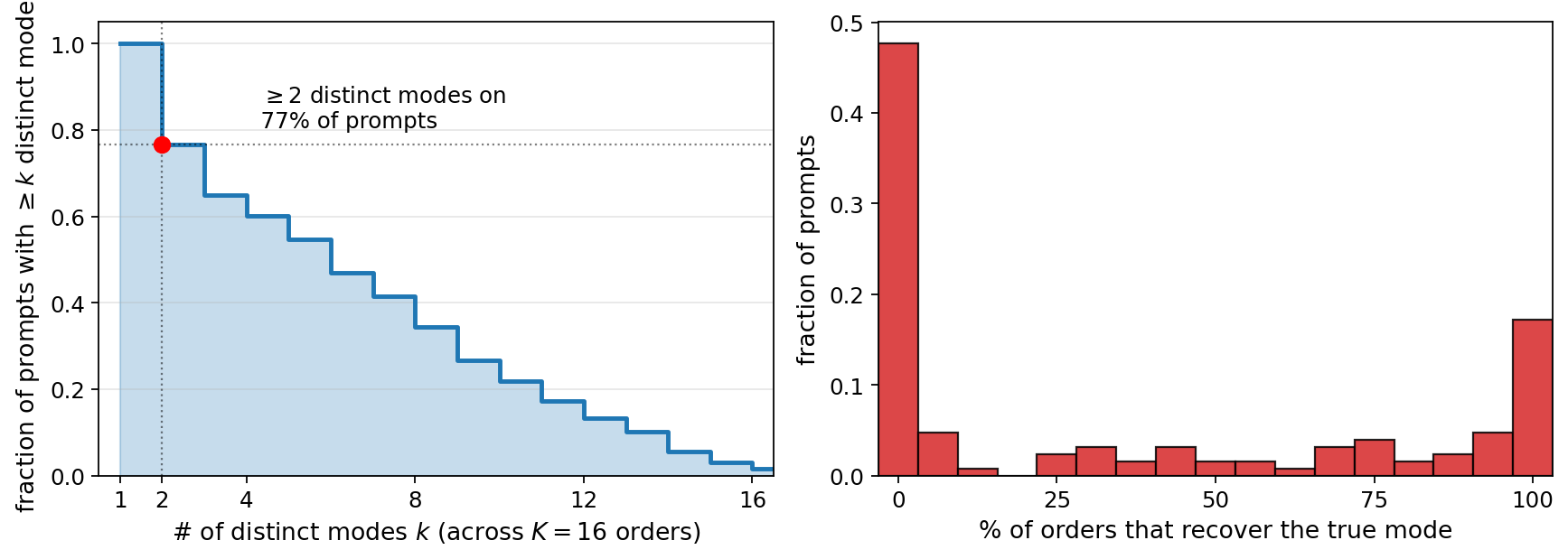}
\caption{On a synthetic PCFG dataset for which the true data mode is computable in closed form, we compare beam-search argmaxes across $K{=}16$ decoding orders on $128$ random length-$4$ prefixes.
\textbf{Left:} Complementary CDF of the number of distinct per-order argmaxes per prompt. A majority of prompts ($77\%$) produce more than one distinct argmax, with mean $5.78$ distinct argmaxes per prompt.
\textbf{Right:} Distribution over prompts of the fraction of orders that recover the closed-form data mode. The distribution is bimodal: on $48\%$ of prompts no order finds the data mode, and on $17\%$ every order does.}
\label{fig:pcfg-phenom}
\end{figure}

We diagnose order dependence on $128$ random length-$4$ prefixes, evaluating $K{=}16$ unmasking orders per prefix. The left panel of Figure~\ref{fig:pcfg-phenom} shows the distribution of the number of distinct per-order argmaxes per prompt: $98/128$ prompts produce two or more distinct argmaxes under $16$ unmasking orders; the mean number of distinct argmaxes per prompt is $5.78$. Two prompts produce a different argmax under every decoding order. These results show that per-order argmaxes disagree on most prompts, even in a synthetic setting.
The right panel of Figure~\ref{fig:pcfg-phenom} shows the distribution over prompts of the fraction of orders that recover the closed-form data mode. This distribution is bimodal: on $48\%$ of prompts no order finds the data mode, and on $17\%$ every order does. This demonstrates that the recovery of the true data mode becomes challenging when the per-order argmaxes disagree.

One might expect the disagreement between per-order argmaxes to shrink as the per-order log-probabilities come to agree. The following proposition shows that the disagreement can remain arbitrarily large.

\begin{theorem}[Argmax pathology]\label{thm:argmax}
Let $T\ge 2$ be the sequence length, $|\V|\ge 2$ the vocabulary size, and let $d\in\{2,4,\dots,T\}$ be any even Hamming distance. For every $\varepsilon>0$ there exists an MDM with $\sup_{x,\sigma}|\log p_\sigma(x)-\tmu(x)|\le\varepsilon$ and two orderings $\sigma,\sigma'\in\mathfrak{S}_T$ such that the per-order modes $x_\sigma:=\arg\max_x\log p_\sigma(x)$ and $x_{\sigma'}$ satisfy $H(x_\sigma, x_{\sigma'})=d$.
\end{theorem}

Intuitively, if two sequences that differ in every position tie under $\tmu$, an order-dependent log-probability difference of only $\varepsilon/T$ per position is enough for two orders to prefer opposite ones. Sending $\varepsilon\to 0$ does \emph{not} force $d\to 0$. The proof (Appendix~\ref{app:proofs}) is constructive: we build an \mbox{AO-ARM} as a product of $d/2$ two-position ``tilt gadgets'', each of which contributes log-probability disagreement of $2\varepsilon/d$ but flips two positions of the per-order argmax. As $\varepsilon\to 0$, the per-gadget log-probability disagreement shrinks while the Hamming distance $d$ between the two argmaxes is untouched.

\subsection{Masked Diffusion Language Model on \mbox{OpenWebText (MDLM-OWT)}: per-order rankings can disagree}\label{sec:phenomenon:mdlm}

To check that the phenomenon is not a small-model artifact, we run the same diagnostic on the publicly released 170M-parameter MDM of \citet{sahoo2024mdlm} trained on \mbox{OpenWebText} (\mbox{MDLM-OWT}), using its released weights without further training. The model does not take the time step as input, and we always decode and score one position at a time in an explicit order, so it behaves exactly as an \mbox{AO-ARM} (\S\ref{sec:setup}). Since we cannot compute the data mode in closed form, we instead study the disagreement of per-order argmaxes and rankings on fixed candidate pools for a set of prompts.

\begin{figure}[t]
\centering
\includegraphics[width=0.95\linewidth]{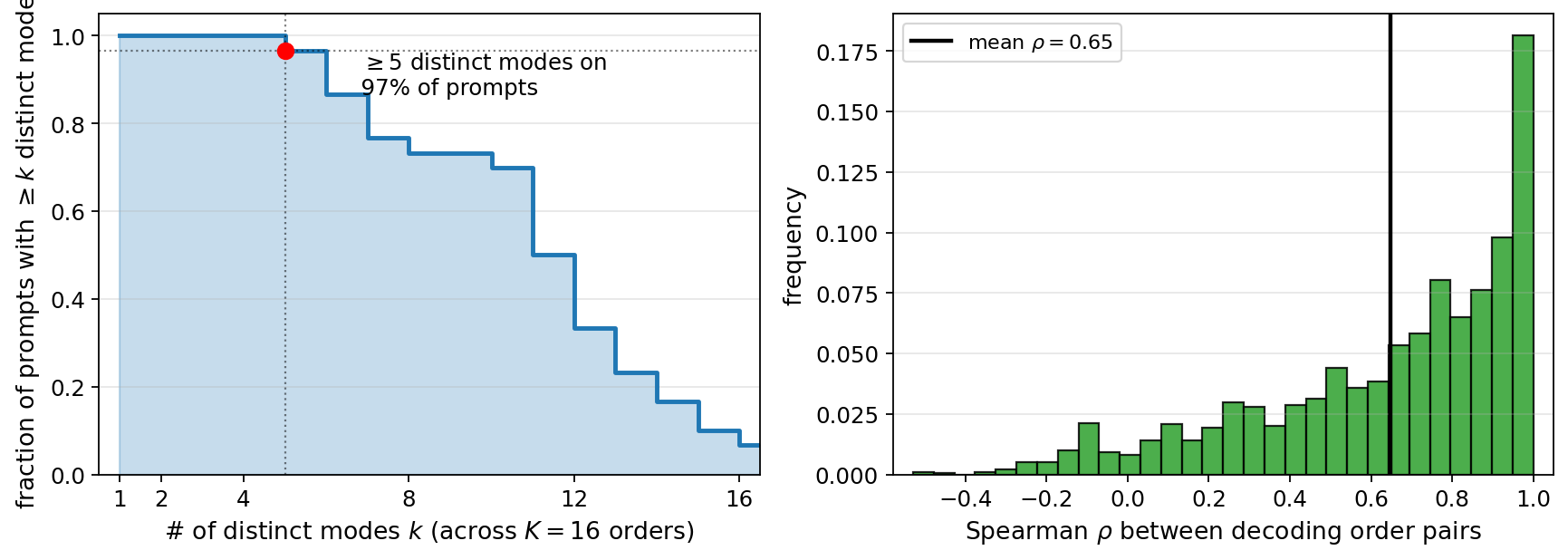}
\caption{We compare the per-order argmaxes and rankings on a published Masked Diffusion Language Model checkpoint.
\textbf{Left:} Complementary CDF of the number of distinct per-order argmaxes per prompt. On average $10.2$ of the $16$ per-order argmaxes of a prompt are distinct; all $16$ differ on $2$ of the $30$ prompts. Note that most of these argmaxes are degenerate, with more than half repeating a single token (\S\ref{sec:phenomenon:mdlm}).
\textbf{Right:} Distribution of pairwise Spearman correlations between rankings of a fixed candidate pool induced by random scoring orders. A perfectly order-invariant model would place all mass at one. The mean correlation over the order pairs is $0.65$.}
\label{fig:mdlm-owt-phenom}
\end{figure}

As prompts we take the first $8$ tokens of $30$ random \mbox{WikiText-103} validation passages, and the model fills the next $56$ positions. For each prompt, we run a beam search for each of $16$ decoding orders to approximate that order's argmax. On average $10.2$ of the $16$ per-order argmaxes of a prompt are distinct, and all $16$ differ on $2$ of the $30$ prompts (Figure~\ref{fig:mdlm-owt-phenom}). Most of these argmaxes are degenerate: $98.1\%$ contain at most $11$ distinct tokens among their $56$ filled positions, and $54.0\%$ are the prompt followed by a single token repeated $56$ times.

Then, we ask whether the ranking of these sequences is consistent across orders. We score each pool under $12$ new random orders, rank the candidates by log-probability under each order, and compare the rankings of every pair of orders by their Spearman correlation $\rho$; a perfectly order-invariant model would give $\rho=1$ for every pair.  Across the $1{,}980$ pairs of scoring orders ($66$ per prompt), the mean $\rho$ is $0.65$ (Figure~\ref{fig:mdlm-owt-phenom}, right), suggesting that rankings also differ across orders. Reproduction details are in Appendix~\ref{app:repro}.

\section{Order-marginalized scoring}\label{sec:method}

The phenomenon of \S\ref{sec:phenomenon} motivates a scoring rule that is invariant to the choice of decoding order. We use the order-marginalized log-likelihood
\(\tmu(x)=\E_{\sigma\sim\mathrm{Unif}(\mathfrak S_T)}[\log p_\sigma(x)]\),
whose negative expectation is the any-order training objective (\S\ref{sec:setup}). We propose two algorithms that target $\tmu$ at decoding time. The first, \mbox{\ourmethod{}-rerank} (Algorithm~\ref{alg:tmu}), reranks a generated candidate pool. The second, \mbox{\ourmethod{}-bon} (Algorithm~\ref{alg:bon}), generates the candidate pool itself by combining an adaptive position selector with stochastic token sampling and then applies \mbox{\ourmethod{}-rerank}.

\paragraph{Algorithm 1: \ourmethod{}-rerank.}
Given a finite pool $C$ of candidate sequences, we draw $M$ orders i.i.d.\ from $\mathrm{Unif}(\mathfrak S_T)$, score every candidate under the same $M$ orders, and return the ranking by $\hatmu_M$.

\begin{algorithm}[h]
\caption{\mbox{\ourmethod{}-rerank}: order-marginalized log-likelihood scoring.}\label{alg:tmu}
\begin{algorithmic}[1]
\Require model $p_\theta$, candidate pool $C$, number of MC samples $M$
\State Sample orders $\sigma_1,\dots,\sigma_M\stackrel{\mathrm{iid}}{\sim}\mathrm{Unif}(\mathfrak{S}_T)$ \Comment{shared by all candidates}
\For{$c\in C$}
  \State $\hatmu_M(c)\gets \frac{1}{M}\sum_{m=1}^{M}\log p_{\sigma_m}(c)$
\EndFor
\State \Return $\{\hatmu_M(c)\}$
\end{algorithmic}
\end{algorithm}

\paragraph{Algorithm 2: \ourmethod{}-bon.}
\mbox{\ourmethod{}-bon} pairs the top-probability adaptive position selector of~\citet{kim2025train} with stochastic token sampling. At each step, a token is sampled from the masked position with the largest single-token marginal probability. The procedure is repeated for $N$ independent rollouts to produce a candidate pool. The best candidate from the pool is selected with \mbox{\ourmethod{}-rerank}.

\begin{algorithm}[h]
\caption{\mbox{\ourmethod{}-bon}: stochastic best-of-$N$ decoding.}\label{alg:bon}
\begin{algorithmic}[1]
\Require model $p_\theta$, prompt $x_P$, particles $N$, token temperature $\tau$, MC samples $M$
\State $C\gets\emptyset$ \Comment{set of distinct completions}
\For{$n=1,\dots,N$}
  \State Initialize $x$ from prompt $x_P$ with all non-prompt positions masked
  \While{$x$ has any masked position}
    \State Compute logits at every masked position from $p_\theta(\cdot\mid x)$
    \State $j^\star \gets \arg\max_j \max_v \log p_\theta(x_j{=}v\mid x)$ over masked $j$ \Comment{top-prob}
    \State Sample $v^\star \sim \mathrm{Categorical}(\mathrm{softmax}(\log p_\theta(\cdot\mid x)_{j^\star}/\tau))$
    \State Set $x_{j^\star}\gets v^\star$
  \EndWhile
  \State $C \gets C \cup \{x\}$ \Comment{set union; identical completions merged}
\EndFor
\State \Return $\arg\max_{c\in C}\hatmu_{M}(c)$ \Comment{Algorithm~\ref{alg:tmu}}
\end{algorithmic}
\end{algorithm}

Besides being the quantity whose expectation any-order training maximizes, $\tmu$ has a second interpretation: up to an additive constant, it is the log-density of the distribution closest to the per-order family $\{p_\sigma\}$ in expected reverse KL, $\E_\sigma\KL(q\|p_\sigma)$.

\begin{theorem}[KL-barycenter]\label{thm:lop}
Let $\Delta(\X)$ be the simplex of probability distributions over $\X{=}\V^T$ and let $q\in\Delta(\X)$. Define $\bar p(x):=Z^{-1}\exp\tmu(x)$ with $Z=\sum_{x\in\X}\exp\tmu(x)<\infty$. Then $\bar p$ is the unique minimizer of the order-averaged reverse KL,
\begin{equation}
\bar p \;=\; \arg\min_{q\in\Delta(\X)}\,\E_\sigma\bigl[\KL(q\|p_\sigma)\bigr].
\label{eq:lop}
\end{equation}
Consequently $\arg\max_x\tmu(x)=\arg\max_x\log\bar p(x)$ is the mode of the logarithmic opinion pool of $\{p_\sigma\}_{\sigma\in\mathfrak S_T}$.
\end{theorem}

The proof is in Appendix~\ref{cr:proof-lop}. Intuitively, $\bar p$ is the normalized geometric mean of the per-order distributions and it is the single distribution closest on average to all of them. A sequence is likely under $\bar p$ only if the orders collectively find it likely: a sequence that some orders favor strongly but others find unlikely receives a low score.

\paragraph{MC sample complexity.}
The estimator $\hatmu_M$ averages the per-order log-likelihood over $M$ random orders. Recall from \eqref{eq:tmu-eps} that $\varepsilon(x)=\sup_\sigma|\log p_\sigma(x)-\tmu(x)|$ is the per-order disagreement, and write $\varepsilon_C:=\max_{c\in C}\varepsilon(c)\le\varepsilon$ for a pool $C$. Hoeffding's inequality applied to log-probabilities in an interval of width $2\varepsilon(x)$ gives a sample-complexity bound for ranking a finite candidate pool with high probability.

\begin{proposition}[MC sample complexity]\label{prop:mc}
For $\sigma_1,\dots,\sigma_M\stackrel{\mathrm{iid}}{\sim}\mathrm{Unif}(\mathfrak S_T)$, the estimator $\hatmu_M(x):=\frac{1}{M}\sum_{m=1}^M\log p_{\sigma_m}(x)$ satisfies, for all $t>0$,
\begin{equation}
\Pr\bigl(|\hatmu_M(x)-\tmu(x)|\ge t\bigr) \;\le\; 2\exp\!\left(-\frac{Mt^2}{2\varepsilon(x)^2}\right),
\label{eq:hoeffding}
\end{equation}
i.e.\ $|\hatmu_M(x)-\tmu(x)|\le\varepsilon(x)\sqrt{2\log(2/\delta)/M}$ with probability $\ge 1-\delta$ (and
$\hatmu_M(x)=\tmu(x)$ if $\varepsilon(x)=0$). Suppose a pool $C$ is scored with the same orders for all candidates or
with independent orders per candidate. If $\tmu$ has a unique maximizer on $C$ with margin
$\Delta_{\mathrm{top}}>0$ over the runner-up, then $M\ge \frac{8\varepsilon_C^2}{\Delta_{\mathrm{top}}^2}
\log(2|C|/\delta)$ orders suffice for $\arg\max_{c\in C}\hatmu_M(c)$ to be that maximizer with probability
$\ge 1-\delta$.
\end{proposition}

The proof is in Appendix~\ref{cr:proof-mc}. The required number of orders grows only logarithmically in the pool size $|C|$ but quadratically in $\varepsilon_C/\Delta_{\mathrm{top}}$.
\section{Experiments}\label{sec:exp}

We evaluate \ourmethod{} in four settings: data-mode recovery on the closed-form PCFG of \S\ref{sec:phenomenon:pcfg} (\S\ref{sec:pcfg-recovery}), Sudoku completion (\S\ref{sec:sudoku}), zero-shot protein-stability prediction with \mbox{ProteinMPNN} on the \mbox{Megascale} benchmark (\S\ref{sec:protein}), and text infilling with \mbox{MDLM-OWT} (\S\ref{sec:infill}). Reproduction details are in Appendix~\ref{app:repro}, and the Sudoku ablations and hyperparameter sweeps are in Appendix~\ref{app:sudoku-detail}.

\subsection{PCFG: data-mode recovery}\label{sec:pcfg-recovery}

We use the same PCFG, MDM, and prompts as in \S\ref{sec:phenomenon:pcfg}. We ask whether \mbox{\ourmethod{}-rerank} helps identify the true data mode from a candidate pool for each prompt. The candidate pool is the set of per-order argmaxes from the diagnostic of \S\ref{sec:phenomenon:pcfg}; the closed-form data mode is contained in the pool for $67$ of the $128$ prompts, yielding an oracle upper bound of $0.523$ for the hit rate of the true data mode. We take the top-ranked candidate under \mbox{\ourmethod{}-rerank} as the prediction of the true data mode, and compare its hit rate with the average hit rate of a per-order argmax.

\begin{table}[h]
\caption{PCFG data-mode hit rate. The per-order argmax baseline is reported with a bootstrap standard error over the $K{=}16$ decoding orders ($10{,}000$ resamples), reflecting uncertainty due to the choice of orders. \mbox{\ourmethod{}-rerank} rows are reported as mean $\pm$ std across 5 replicates with different random scoring-order seeds. The oracle upper bound is the fraction of prompts whose pool contains the closed-form data mode.}
\label{tab:pcfg-recovery}
\centering
\small
\begin{tabular}{lr}
\toprule
Method & data-mode hit rate \\
\midrule
Per-order argmax, averaged over $16$ orders & $0.360 \pm 0.007$ \\
\midrule
\mbox{\ourmethod{}-rerank}, $M{=}2$            & $0.470 \pm 0.023$ \\
\mbox{\ourmethod{}-rerank}, $M{=}4$            & $0.483 \pm 0.015$ \\
\mbox{\ourmethod{}-rerank}, $M{=}8$            & $0.498 \pm 0.017$ \\
\mbox{\ourmethod{}-rerank}, $M{=}16$           & $\mathbf{0.509 \pm 0.007}$ \\
\midrule
Oracle upper bound      & $0.523$ \\
\bottomrule
\end{tabular}
\end{table}

Reranking the pool by \ourmethod{} raises the data-mode hit rate from $0.36$ to $0.51$, closing most of the gap to the oracle (Table~\ref{tab:pcfg-recovery}).

\subsection{Sudoku completion}\label{sec:sudoku}

Next, we evaluate \ourmethod{} on Sudoku completion. We flatten $9\times 9$ Sudoku grids to sequences of length $T{=}81$ over the $|\V|{=}9$ digits and train an 800K-parameter MDM on solved grids.  We generate sequences conditioned on $h\in\{25,28,31\}$ given digits (hints) and evaluate whether the generated sequence matches the unique ground-truth solution.

We report the fraction $p$ of puzzles solved out of $150$ puzzles per hint count. We compare three deterministic single-order decoders. \emph{L2R} fills positions $0,1,\dots,T{-}1$ in order with beam search over $16$ beams. \emph{Top-prob} is the adaptive position selector of \citet{kim2025train}, which unmasks the position with the highest single-token marginal probability, and emits the argmax token at that position. \emph{Top-prob-margin} is the refinement introduced by \citet{kim2025train}, which instead picks the position with the largest gap between its top-1 and top-2 token log-probabilities.

As \mbox{\ourmethod{}-bon} uses more forward passes than the baselines, we introduce two additional baselines that use at least as many forward passes as \mbox{\ourmethod{}-bon} at $N{=}512$: \emph{single-order best-of-$N$} runs Algorithm~\ref{alg:bon} with $N{=}1024$ and $M{=}1$, so that one random order scores the pool, and \emph{top-prob beam search} keeps the $B{=}2560$ partial sequences with the highest cumulative log-probability, each beam revealing its own most confident position. We run our \mbox{\ourmethod{}-bon} decoder at $N\in\{128,512\}$ with token temperature $\tau=0.7$ and $M=4$.

\begin{table}[h]
\caption{Sudoku exact-match accuracy at hint counts $h$. The fraction of $n{=}150$ puzzles solved $\pm$ binomial standard error. The last column is the number of forward passes per puzzle at $h=25/28/31$, counted at the model call (one length-$81$ sequence is one pass).}
\label{tab:sudoku}
\centering
\small
\setlength{\tabcolsep}{3pt}
\begin{tabular}{lrrrr}
\toprule
Method & $h{=}25$ & $h{=}28$ & $h{=}31$ & forward passes \\
\midrule
L2R, beam 16                                  & $0.040\!\pm\!0.016$ & $0.033\!\pm\!0.015$ & $0.073\!\pm\!0.021$ & 876 / 828 / 780 \\
top-prob~\citep{kim2025train}                 & $0.147\!\pm\!0.029$ & $0.340\!\pm\!0.039$ & $0.600\!\pm\!0.040$ & 56 / 53 / 50 \\
top-prob-margin~\citep{kim2025train}          & $0.187\!\pm\!0.032$ & $0.313\!\pm\!0.038$ & $0.633\!\pm\!0.039$ & 56 / 53 / 50 \\
single-order best-of-$N$, $N{=}1024$          & $0.453\!\pm\!0.041$ & $0.673\!\pm\!0.038$ & $0.880\!\pm\!0.027$ & 71.6k / 61.4k / 54.2k \\
top-prob beam search, $B{=}2560$              & $0.187\!\pm\!0.032$ & $0.367\!\pm\!0.039$ & $0.600\!\pm\!0.040$ & 134k / 126k / 119k \\
\midrule
\mbox{\ourmethod{}-bon}, $N{=}128$ \emph{(ours)}     & $0.533\!\pm\!0.041$ & $0.767\!\pm\!0.035$ & $0.920\!\pm\!0.022$ & 21.4k / 14.9k / 10.1k \\
\mbox{\ourmethod{}-bon}, $N{=}512$ \emph{(ours)}     & $\mathbf{0.647\!\pm\!0.039}$ & $\mathbf{0.853\!\pm\!0.029}$ & $\mathbf{0.940\!\pm\!0.019}$ & 64.7k / 45.7k / 33.6k \\
\bottomrule
\end{tabular}
\end{table}

\paragraph{\ourmethod{}-bon outperforms single-order baselines at every hint level.}
At all three hint counts, \mbox{\ourmethod{}-bon} with $N{=}512$ outperforms every baseline in Table~\ref{tab:sudoku}, including the two that use more forward passes; its smallest margin is $+0.060$, over single-order best-of-$N$ at $h{=}31$ (paired exact \mbox{McNemar} $p\le 0.049$ at every hint count; Table~\ref{tab:sudoku-mcnemar}). Accuracy improves with the number of rollouts $N$ across the range we test, from $0.65$ at $N{=}32$ to $0.88$ at $N{=}1024$ ($h{=}28$), with diminishing returns at larger $N$ (Appendix~\ref{app:sudoku-detail}). The full scaling curve and the component ablations of Algorithm~\ref{alg:bon} are in Appendix~\ref{app:sudoku-detail}.

Sudoku at $\le 31$ hints has many locally valid partial completions that are globally inconsistent with the unique solution. We hypothesize that a deterministic single-order top-prob decoder commits to such partial completions that are considered likely under its single order. Stochastic top-prob at $\tau=0.7$ instead produces a pool that covers several such completions. The $\tmu$-reranker then selects among them, so \mbox{\ourmethod{}-bon} approximates the mode of $\bar p\propto\exp\tmu$ over the sampled pool with a tractable best-of-$N$ decoder.

\paragraph{Compute cost.}
\mbox{\ourmethod{}-bon} trades compute for accuracy: top-prob costs $T-h$ forward passes per puzzle (one per unfilled position), whereas \mbox{\ourmethod{}-bon} costs $N(T-h)$ passes for the $N$ rollouts plus $UMT$ for scoring the $U\le N$ distinct candidates under $M$ orders. At $N{=}512$ and $M{=}4$ this is $1{,}155\times$, $862\times$ and $672\times$ the forward passes of top-prob at $h=25$, $28$ and $31$ (Table~\ref{tab:sudoku-wallclock}).

\subsection{Megascale: zero-shot protein-stability prediction}\label{sec:protein}

Predicting how mutations change folding stability is important for engineering proteins in drug discovery~\citep{tsuboyama2023megascale}. \mbox{ProteinMPNN} \citep{dauparas2022proteinmpnn} is a 1.7M-parameter \mbox{AO-ARM} trained to predict amino-acid identity at every position of a protein conditioned on fixed backbone coordinates. A standard recipe in protein engineering uses $\log p(\text{sequence}\mid\text{backbone})$ as a zero-shot proxy for folding stability~\citep{dieckhaus2024transfer,deng2025predicting}, following the intuition that sequences that have higher probabilities of fitting a backbone structure are likely more thermostable. The \mbox{Megascale} dataset \citep{tsuboyama2023megascale} reports experimental folding stabilities \mbox{$\Delta\Delta G$} for single-amino-acid \emph{mutants} of reference sequences (\emph{wild types}, henceforth WTs; a mutant is a sequence that differs from its WT in exactly one residue). We use $337$ WTs and their $306{,}501$ single mutants (Appendix~\ref{app:repro}).

A common scoring rule, the default of \mbox{ProteinMPNN}'s scoring script, draws a fresh random order $\sigma$ for every sequence \citep{dauparas2022proteinmpnn}. We instead score all mutants of a wild type under the same $M$ random orders and average (\mbox{\ourmethod{}-rerank} with shared orders, Algorithm~\ref{alg:tmu}, as in \mbox{StaB-ddG} \citep{deng2025predicting}), which costs $M$ forward passes per mutant. The performance metric is the \emph{per-wild-type} Spearman correlation $\rho$ between the model log-probability and the experimental \mbox{$\Delta\Delta G$} of a WT's mutants; a positive $\rho$ means that higher log-probability is associated with greater stability. We report the mean of $\rho$ across the $337$ WTs with a bootstrap standard error from $10{,}000$ WT-level resamples. We also report the paired per-WT difference $\Delta\rho$ from a single random order shared by a WT's mutants, averaged over $32$ such orders, and the number $n_\uparrow$ of WTs with $\Delta\rho>0$ (Table~\ref{tab:megascale}). Finally, we report enrichment@$k=(\bar y_{k}-\bar y)/(\bar y^{\star}_{k}-\bar y)$, averaged over WTs, where $\bar y$ is the mean $\Delta\Delta G$ over a WT's mutants and $\bar y_{k}$, $\bar y^{\star}_{k}$ that of its top-$k$ mutants by score and by $\Delta\Delta G$; a random pick scores $0$ in expectation and a perfect ranking $1$.

\begin{table}[h]
\caption{Zero-shot protein-stability prediction on \mbox{Megascale} ($337$ WTs). Cost is \mbox{ProteinMPNN} forward passes per mutant. Mean $\rho$ is $\pm$ bootstrap standard error over WTs. $\Delta\rho$ is the paired per-WT difference from a fixed shared random order, and $n_\uparrow$ the number of WTs with $\Delta\rho>0$. Enrichment@$k$ is $0$ in expectation for a random pick and $1$ for the $k$ most stable mutants.}
\label{tab:megascale}
\centering
\footnotesize
\setlength{\tabcolsep}{3.5pt}
\begin{tabular}{lrrcrr}
\toprule
Method & Cost & mean $\rho$ & enrichment@5/10/20 & $\Delta\rho$ [95\% CI] & $n_\uparrow$ \\
\midrule
Random $\sigma$ per mutant            & 1  & $+0.463\pm0.008$ & .417 / .430 / .445 & $-0.0706$ [$-0.0744$, $-0.0667$] & 4 \\
Fixed L2R                             & 1  & $+0.532\pm0.009$ & .447 / .458 / .476 & $-0.0017$ [$-0.0036$, $+0.0002$] & 167 \\
Fixed shared random order             & 1  & $+0.534\pm0.009$ & .451 / .463 / .476 & $0$ & --- \\
Shared \ourmethod{}, $M{=}4$          & 4  & $+0.542\pm0.009$ & .457 / .468 / .483 & $+0.0083$ [$+0.0074$, $+0.0092$] & 278 \\
Shared \ourmethod{}, $M{=}32$         & 32 & $\mathbf{+0.545\pm0.009}$ & .463 / .474 / .485 & $\mathbf{+0.0111}$ [$+0.0106$, $+0.0116$] & 335 \\
\bottomrule
\end{tabular}
\end{table}

Most of the improvement comes from sharing the scoring orders across a wild type's mutants (Table~\ref{tab:megascale}). A single random order shared by all mutants of a WT improves $\rho$ over a fresh order per mutant by $+0.0706$ [$+0.0667$, $+0.0744$] (better on $333$ of $337$ WTs). Averaging over shared orders adds a smaller but consistent gain, $+0.0083$ [$+0.0074$, $+0.0092$] at $M{=}4$ and $+0.0111$ [$+0.0106$, $+0.0116$] at $M{=}32$ (better on $335$ of $337$ WTs), while the fixed L2R order is no better than a random shared one ($-0.0017$ [$-0.0036$, $+0.0002$]).

\subsection{Text infilling with MDLM-OWT}\label{sec:infill}

Finally, we test \mbox{\ourmethod{}-rerank} on text infilling with \mbox{MDLM-OWT}. In each of $300$ \mbox{WikiText-103} validation passages of $52$ tokens, we mask the $4$-token span that follows the first $24$ tokens. For each passage, the candidate pool is $64$ samples of the span, each drawn under its own uniformly random span order at temperature $1$, and deduplicated ($53.0$ distinct candidates on average).
We compare four ways of choosing a candidate from the pool (Table~\ref{tab:infill}). Single-order reranking picks the candidate with the highest log-probability of its span given the context, computed under one random order of the span positions; \mbox{\ourmethod{}-rerank} averages this score over $M$ orders. As references, a uniform pick takes a random candidate from the pool, and the pool oracle reports, for each metric, the best value attained by any candidate in the pool, an upper bound for any reranker.

Reranking by model log-probability helps: single-order reranking improves F1 over a uniform pick by $+0.0936$ [$+0.0773$, $+0.1106$] (paired $95\%$ bootstrap CI over passages). Order marginalization does not help further: \mbox{\ourmethod{}-rerank} with $M{=}4$ differs from single-order reranking by $+0.0028$ [$-0.0047$, $+0.0105$] F1 (Table~\ref{tab:infill}).

\begin{table}[h]
\caption{Span infilling with \mbox{MDLM-OWT} on $300$ \mbox{WikiText-103} validation passages. Cost is sequence forward passes per passage. F1 is $\pm$ bootstrap standard error over passages. The \mbox{\ourmethod{}-rerank} rows average over random $M$-subsets of the $S{=}16$ scoring orders; single-order rerank averages over the $S$ orders used alone.}
\label{tab:infill}
\centering
\small
\begin{tabular}{lrrrr}
\toprule
Arm & cost & exact match & token acc. & F1 \\
\midrule
uniform pick from the pool              & 256  & $0.005$ & $0.164$ & $0.204\pm0.009$ \\
single-order rerank                     & 468  & $0.054$ & $0.258$ & $0.297\pm0.015$ \\
\mbox{\ourmethod{}-rerank}, $M{=}4$            & 1104 & $0.054$ & $0.264$ & $0.300\pm0.015$ \\
\mbox{\ourmethod{}-rerank}, $M{=}16$           & 3649 & $0.057$ & $0.260$ & $0.295\pm0.016$ \\
pool oracle                             & 256  & $0.150$ & $0.530$ & $0.575\pm0.015$ \\
\bottomrule
\end{tabular}
\end{table}

\section{Discussion}\label{sec:discuss}

In this paper we identified a phenomenon in any-order autoregressive models and masked diffusion models: scoring a candidate sequence under a single decoding order is a noisy proxy for the model's actual belief about the candidate. Per-order argmaxes and per-order rankings of fixed candidate pools disagree on most inputs. Building on this observation, we proposed \ourmethod{}, a simple Monte Carlo estimator of the order-marginalized log-likelihood \mbox{$\tmu(x)=\E_\sigma[\log p_\sigma(x)]$}. Used as a reranker, \ourmethod{} closes a substantial fraction of the per-order baseline's gap to the oracle on a closed-form PCFG, and improves zero-shot protein-stability prediction on \mbox{Megascale} by $+0.011$ in Spearman correlation over a single shared order. Used inside a stochastic best-of-$N$ decoder, it raises Sudoku exact-match accuracy by $6$ to $19$ percentage points over single-order best-of-$N$, which uses at least as many forward passes.

Our work has several limitations. The improvements we report are on tasks where no decoding order is structurally privileged: the closed-form PCFG, Sudoku completion, and protein-stability ranking. We expect the gain from \ourmethod{} to depend on the disagreement between per-order log-likelihoods and on whether the candidate pool contains the mode of $\bar p$. On text infilling with \mbox{MDLM-OWT} (\S\ref{sec:infill}), \mbox{\ourmethod{}-rerank} matches but does not improve on reranking under a single random order; whether order marginalization helps on code and other text tasks remains to be validated. We also restrict our experiments to the position-by-position decoding regime; an empirical study of the block-parallel extension in Appendix~\ref{app:parallel} is future work, as are choosing the number of orders $M$ adaptively and comparing \ourmethod{} with the post-hoc scorers of \S\ref{sec:related}.

Overall, our results suggest that order marginalization is a useful alternative to per-order scoring for order-agnostic tasks where log-likelihood tracks the quantity of interest.

\begin{ack}
We thank Nathaniel Diamant for helpful discussions. Arthur Deng is supported by the Stanford HAI Data Science Fellowship and the Stanford Artificial Intelligence Laboratory (SAIL) Stanley Fellowship.
\end{ack}

\newpage

\bibliographystyle{unsrtnat}
\bibliography{camera_ready_references}

\newpage
\appendix

\theoremstyle{plain}
\newtheorem{crprop}{Proposition}[section]
\newtheorem{crlemma}[crprop]{Lemma}
\newtheorem{crcor}[crprop]{Corollary}
\theoremstyle{definition}
\newtheorem{crdef}[crprop]{Definition}
\theoremstyle{remark}
\newtheorem{crremark}[crprop]{Remark}
\providecommand{\one}{\mathbf{1}}
\providecommand{\Unif}{\mathrm{Unif}}
\providecommand{\OSP}{\mathrm{OSP}_T}
\providecommand{\TC}{\mathrm{TC}}
\providecommand{\tmunu}{\tilde\mu_\nu}
\providecommand{\epsnu}{\varepsilon_\nu}
\providecommand{\Dtop}{\Delta_{\mathrm{top}}}
\providecommand{\gL}{\mathsf L}
\providecommand{\gR}{\mathsf R}
\providecommand{\gS}{\mathsf S}

\section{Proofs}\label{app:proofs}

Throughout this appendix $\sigma\sim\Unif(\mathfrak S_T)$, $\V$ is the output vocabulary (\texttt{[MASK]} excluded), and all conditionals are strictly positive on $\V$. For a finite pool $C\subset\X$ we write $\varepsilon_C:=\max_{c\in C}\varepsilon(c)\le\varepsilon$ for the disagreement restricted to the pool. Appendix~\ref{app:parallel} sketches an extension to parallel decoding.

\subsection{Proof of Proposition~\ref{thm:argmax} (argmax pathology)}\label{cr:proof-argmax}

\textbf{Construction.} Fix $\varepsilon>0$ and an even $d$ with $2\le d\le T$, and set $\alpha:=4\varepsilon/d$. Fix two distinct tokens $0,1\in\V$. Choose $d/2$ disjoint pairs of positions $(i_g,j_g)$ with $i_g<j_g$, $g=1,\dots,d/2$ (the \emph{tilt gadgets}); the remaining $T-d$ positions are \emph{constant}. For a gadget position $k\in\{i_g,j_g\}$ with partner $\bar k$, every revealed set $S\not\ni k$, every $x_S$ and every $b\in\V$, let
\begin{gather*}
p_\theta(x_k{=}b\mid x_S)=Z^{-1}\exp\bigl(\alpha\,\one[b=\tau_k(x_S)]\bigr),\qquad Z:=e^{\alpha}+|\V|-1,\\
\tau_k(x_S)=x_{\bar k}\ \text{ if }\bar k\in S;\qquad \tau_{i_g}(x_S)=0\ \text{ if }j_g\notin S;\qquad \tau_{j_g}(x_S)=1\ \text{ if }i_g\notin S .
\end{gather*}
Every constant position $c$ has the context-free conditional $p_\theta(x_c{=}b\mid x_S)=q(b)\propto\exp(\one[b=0])$. All conditionals are strictly positive, and all gadget conditionals share the normalizer $Z$.

\textbf{Factorization.} A gadget conditional depends on $x_S$ only through the partner, so for every $\sigma$ and $x$
\[
\log p_\sigma(x)=\sum_{g=1}^{d/2}f^\sigma_g(x_{i_g},x_{j_g})+\sum_{c}\log q(x_c),\qquad
f^\sigma_g=\begin{cases}\gL, & \sigma\text{ reveals }i_g\text{ before }j_g,\\ \gR, &\text{otherwise,}\end{cases}
\]
where $\gL(a,b):=\alpha(\one[a=0]+\one[b=a])-2\log Z$ and $\gR(a,b):=\alpha(\one[b=1]+\one[a=b])-2\log Z$.

\textbf{Modes.} Let $\sigma$ reveal $i_g$ before $j_g$ for every $g$ (e.g.\ L$\to$R), and let $\sigma'$ reveal $j_g$ before $i_g$ for every $g$ (e.g.\ R$\to$L). Each of $\log p_\sigma$ and $\log p_{\sigma'}$ is a sum of functions of disjoint coordinate blocks, so its joint maximizer over $\V^T$ is found block by block. We have $\gL(a,b)\le2\alpha-2\log Z$ with equality iff $a=b=0$, $\gR(a,b)\le2\alpha-2\log Z$ with equality iff $a=b=1$, and $q$ is uniquely maximized at $0$. Hence $x_\sigma$ is unique and equals $0$ everywhere, while $x_{\sigma'}$ is unique and equals $1$ on the gadgets and $0$ on the constant positions; so $H(x_\sigma,x_{\sigma'})=d$.

\textbf{Disagreement.} Under $\sigma\sim\Unif(\mathfrak S_T)$ each $i_g$ precedes $j_g$ with probability $1/2$, and the constant terms do not depend on $\sigma$. Hence $\tmu(x)=\sum_g\frac12(\gL+\gR)(x_{i_g},x_{j_g})+\sum_c\log q(x_c)$ and
\[
\log p_\sigma(x)-\tmu(x)=\sum_{g=1}^{d/2}\pm\tfrac12(\gL-\gR)(x_{i_g},x_{j_g}),
\]
with sign $+$ if $\sigma$ reveals $i_g$ first and $-$ otherwise, and $(\gL-\gR)(a,b)=\alpha\bigl(\one[a=0]-\one[b=1]\bigr)\in\{-\alpha,0,\alpha\}$.
Thus $|\log p_\sigma(x)-\tmu(x)|\le\frac d2\cdot\frac\alpha2=\varepsilon$ for all $x$ and all orders, with equality at $x=0^T$ under the order $\sigma$ of the Modes paragraph; each gadget contributes at most $\alpha/2=2\varepsilon/d$.

\textbf{Limit.} The modes depend on $\alpha$ only through the sign $\alpha>0$, so letting $\varepsilon\to0$ leaves $x_\sigma$, $x_{\sigma'}$ and $H(x_\sigma,x_{\sigma'})=d$ unchanged.\hfill$\square$

\subsection{Proof of Proposition~\ref{thm:lop} (KL-barycenter)}\label{cr:proof-lop}

The divergence in \eqref{eq:lop} is $\KL(q\|p_\sigma)$, with the free distribution $q$ in the first argument; this is the \emph{reverse} (exclusive) KL. For every $q\in\Delta(\X)$,
\begin{align*}
\E_\sigma[\KL(q\|p_\sigma)]&=\sum_x q(x)\log q(x)-\sum_x q(x)\,\E_\sigma[\log p_\sigma(x)]\\
&=\sum_x q(x)\bigl(\log q(x)-\tmu(x)\bigr)=\KL(q\|\bar p)-\log Z,
\end{align*}
using $\tmu=\log\bar p+\log Z$. Since $\KL(q\|\bar p)\ge0$ with equality iff $q=\bar p$, the minimizer is unique and equals $\bar p$ ($\bar p>0$ because all conditionals are positive). The mode statement holds because $\log\bar p$ and $\tmu$ differ by a constant.\hfill$\square$

\subsection{Proof of Proposition~\ref{prop:mc} (MC sample complexity)}\label{cr:proof-mc}

\textbf{Concentration.} The variables $Y_m:=\log p_{\sigma_m}(x)$ are i.i.d.\ with mean $\tmu(x)$ and values in an interval of width $2\varepsilon(x)$. Hoeffding's inequality gives $\Pr(|\hatmu_M(x)-\tmu(x)|\ge t)\le2\exp(-2Mt^2/(2\varepsilon(x))^2)=2\exp(-Mt^2/(2\varepsilon(x)^2))$, and setting the bound equal to $\delta$ gives the interval. If $\varepsilon(x)=0$, every $Y_m$ equals $\tmu(x)$.

\textbf{Top candidate.} Let $c^\star$ be the maximizer of $\tmu$ on $C$, and let $E:=\{|\hatmu_M(c)-\tmu(c)|<\Dtop/2\ \text{for all }c\in C\}$. On $E$, for every $c\ne c^\star$, $\hatmu_M(c^\star)>\tmu(c^\star)-\Dtop/2\ge\tmu(c)+\Dtop/2>\hatmu_M(c)$. We apply the concentration bound to each candidate and take a union bound. The union bound needs no independence across candidates, so it holds for shared orders and for independent orders. This gives $\Pr(E^c)\le\sum_{c\in C}2\exp(-M\Dtop^2/(8\varepsilon(c)^2))\le2|C|\exp(-M\Dtop^2/(8\varepsilon_C^2))\le\delta$ under the stated $M$ (if $|C|=1$ or $\varepsilon_C=0$ the claim is trivial).

\textbf{Full ranking.} Repeat the argument with $\Delta$ in place of $\Dtop$: on $\{|\hatmu_M(c)-\tmu(c)|<\Delta/2\ \text{for all }c\}$ every pair keeps its strict order.\hfill$\square$

\section{Extension to parallel decoding}\label{app:parallel}

This appendix outlines an extension of the formulation of \S\ref{sec:setup} to schedules that unmask several positions per step. We do not use these schedules in our experiments, and we leave complete proofs to future work. Throughout, the conditionals~\eqref{eq:cond} are fixed and strictly positive.

\paragraph{Block schedules.}
A block schedule is an ordered partition $\pi=(B_1,\dots,B_K)$ of $[T]$ into nonempty blocks. It reveals $B_k$ at step $k$, sampling the positions of a block independently given the earlier blocks:
\begin{equation*}
\log p_\pi(x)=\sum_{k=1}^{K}\sum_{j\in B_k}\log p_\theta\bigl(x_j\mid x_{B_1\cup\dots\cup B_{k-1}}\bigr).
\end{equation*}
A permutation is the schedule with $T$ singleton blocks. For a law $\nu$ over schedules, let $\tmunu(x):=\E_{\pi\sim\nu}[\log p_\pi(x)]$ and $\epsnu:=\max_x\max_{\pi\in\mathrm{supp}\,\nu}|\log p_\pi(x)-\tmunu(x)|$; for $\nu=\Unif(\mathfrak S_T)$ these are $\tmu$ and $\varepsilon$. For a denoiser without time input, the $R$-step \mbox{MDLM} sampler \citep{sahoo2024mdlm} reveals each position at step $k$ independently with a probability determined by the noise schedule; it therefore follows a random schedule with at most $R$ blocks, drawn from a law $\nu_{\alpha,R}$ whose mass depends on a schedule only through its block sizes $(|B_1|,\dots,|B_K|)$.

\paragraph{Propositions~\ref{thm:lop} and~\ref{prop:mc} for block schedules.}
The proofs of Propositions~\ref{thm:lop} and~\ref{prop:mc} require only that the per-order scores be bounded and that each $p_\sigma$ be a normalized distribution, and both properties hold for block schedules. Consequently, for any law $\nu$, $\bar p_\nu\propto\exp\tmunu$ is the unique minimizer of $\E_{\pi\sim\nu}\KL(q\|p_\pi)$, and the average of $\log p_\pi$ over $M$ schedules drawn i.i.d.\ from $\nu$ estimates $\tmunu$ with the sample complexity of Proposition~\ref{prop:mc}, with $\epsnu$ in place of $\varepsilon$.

\paragraph{Total-correlation decomposition.}
Let $\TC_\pi(x)$ denote the average of $\log p_\sigma(x)$ over the orders $\sigma$ that reveal the blocks of $\pi$ in sequence, minus $\log p_\pi(x)$; it vanishes for permutations. For laws whose mass depends only on the block sizes, such as $\nu_{\alpha,R}$,
\begin{equation*}
\tmunu(x)=\tmu(x)-\E_{\pi\sim\nu}\TC_\pi(x).
\end{equation*}
In a well-specified model with joint $P$, $\TC_\pi(x)$ is the pointwise total correlation of each block conditioned on the preceding blocks, and its expectation under $P$ is nonnegative; block decoding therefore underestimates $\log P$ on average by the within-block dependence it neglects. The disagreement $\epsnu$ is controlled by the spread of this term: $\epsnu\le\varepsilon+\tau_\nu$ for such laws and $\epsnu\le2\varepsilon+\tau_\nu$ for any law, where $\tau_\nu:=\max_x\max_{\pi\in\mathrm{supp}\,\nu}\bigl|\TC_\pi(x)-\E_{\pi'\sim\nu}\TC_{\pi'}(x)\bigr|$. We leave to future work whether parallel decoding increases or decreases the disagreement of trained models.

\section{Sudoku: compute scaling and ablations}\label{app:sudoku-detail}

\begin{table}[h]
\caption{Paired exact two-sided \mbox{McNemar} tests for Table~\ref{tab:sudoku}: \mbox{\ourmethod{}-bon} ($N{=}512$, $M{=}4$) against each other row. Each cell is $+a/-b$, where $a$ puzzles are solved only by \mbox{\ourmethod{}-bon} and $b$ only by the other row ($n{=}150$ per hint count), and the two-sided $p$-value.}
\label{tab:sudoku-mcnemar}
\centering
\footnotesize
\begin{tabular}{lrrr}
\toprule
Row & $h{=}25$ & $h{=}28$ & $h{=}31$ \\
\midrule
L2R, beam 16                          & $+92/-1$, $1.9{\times}10^{-26}$ & $+123/-0$, $1.9{\times}10^{-37}$ & $+132/-2$, $8.3{\times}10^{-37}$ \\
top-prob                              & $+75/-0$, $5.3{\times}10^{-23}$ & $+77/-0$, $1.3{\times}10^{-23}$ & $+51/-0$, $8.9{\times}10^{-16}$ \\
top-prob-margin                       & $+71/-2$, $5.7{\times}10^{-19}$ & $+81/-0$, $8.3{\times}10^{-25}$ & $+46/-0$, $2.8{\times}10^{-14}$ \\
single-order best-of-$N$, $N{=}1024$  & $+33/-4$, $1.1{\times}10^{-6}$ & $+31/-4$, $3.5{\times}10^{-6}$ & $+13/-4$, $0.049$ \\
top-prob beam search, $B{=}2560$      & $+69/-0$, $3.4{\times}10^{-21}$ & $+73/-0$, $2.1{\times}10^{-22}$ & $+51/-0$, $8.9{\times}10^{-16}$ \\
\mbox{\ourmethod{}-bon}, $N{=}128$           & $+17/-0$, $1.5{\times}10^{-5}$ & $+13/-0$, $2.4{\times}10^{-4}$ & $+3/-0$, $0.25$ \\
\bottomrule
\end{tabular}
\end{table}

Table~\ref{tab:sudoku-wallclock} reports the wall-clock time per puzzle; the timed runs reproduce the per-puzzle outcomes of Table~\ref{tab:sudoku} exactly. \mbox{\ourmethod{}-bon} batches its $N$ rollouts and its scoring passes, whereas top-prob decodes a single sequence.

\begin{table}[h]
\caption{Wall-clock seconds per Sudoku puzzle, mean over the $n{=}150$ puzzles per hint count, each decoded alone after an untimed warm-up on one \mbox{NVIDIA RTX 5090}. \mbox{\ourmethod{}-bon} uses $N{=}512$ and $M{=}4$. The last two columns give its cost relative to top-prob in time and in forward passes (Table~\ref{tab:sudoku}).}
\label{tab:sudoku-wallclock}
\centering
\small
\begin{tabular}{lrrrr}
\toprule
Hints & top-prob (s) & \mbox{\ourmethod{}-bon} (s) & time ratio & forward-pass ratio \\
\midrule
$h{=}25$ & $0.091$ & $0.46$ & $5.0\times$ & $1{,}155\times$ \\
$h{=}28$ & $0.085$ & $0.34$ & $4.0\times$ & $862\times$ \\
$h{=}31$ & $0.059$ & $0.28$ & $4.8\times$ & $672\times$ \\
\bottomrule
\end{tabular}
\end{table}

The table below reports the accuracy of \mbox{\ourmethod{}-bon} for different numbers of rollouts $N$ at $h{=}28$ on $n{=}100$ puzzles. The second row scores the same candidate pools under a single order ($M{=}1$). Scoring with $M{=}4$ orders is more accurate than scoring with one at every $N$.

\begin{center}\small
\begin{tabular}{lrrrrrr}
\toprule
$N$                                   & 32   & 64   & 128  & 256  & 512  & 1024 \\
\midrule
\mbox{\ourmethod{}-bon} ($M{=}4$)            & $0.65$ & $0.72$ & $0.77$ & $0.82$ & $0.86$ & $0.88$ \\
single-order scoring ($M{=}1$)        & $0.59$ & $0.62$ & $0.65$ & $0.69$ & $0.70$ & $0.68$ \\
\bottomrule
\end{tabular}
\end{center}

Table~\ref{tab:sudoku-ablate} ablates each component of Algorithm~\ref{alg:bon} at $h{=}28$ with $N{=}128$ on $n{=}100$ puzzles. Replacing the top-prob proposal with uniformly random orders lowers accuracy from $0.77$ to $0.00$, and selecting the rollout with the highest cumulative log-probability instead of reranking by $\tmu$ lowers it to $0.37$. Accuracy is highest for $\tau$ between $0.7$ and $1.0$. Rescoring the same candidate pools with $M{=}4$ orders instead of one solves $12$ additional puzzles and none fewer (exact \mbox{McNemar} $p=4.9{\times}10^{-4}$); larger $M$ does not change the accuracy.

\begin{table}[h]
\caption{Sudoku ablations of \mbox{\ourmethod{}-bon} at $h{=}28$ with $N{=}128$ on $n{=}100$ puzzles. Errors are binomial standard errors $\sqrt{p(1-p)/n}$. The default uses $\tau{=}0.7$ and $M{=}4$; the $M$ rows rescore the default's candidate pools.}
\label{tab:sudoku-ablate}
\centering
\small
\begin{tabular}{lr}
\toprule
Configuration & exact-match accuracy \\
\midrule
\mbox{\ourmethod{}-bon}, $\tau{=}0.7$, $M{=}4$ \emph{(default)}                    & $0.77\!\pm\!0.042$ \\
\quad with random-$\sigma$ instead of top-prob (proposal ablation)         & $0.00\!\pm\!0.000$ \\
\quad with $\arg\max$ cumulative log-probability instead of $\tmu$-rerank  & $0.37\!\pm\!0.048$ \\
\quad with $\tau{=}0.3$ (token sampling)                                   & $0.43\!\pm\!0.050$ \\
\quad with $\tau{=}0.5$                                                    & $0.68\!\pm\!0.047$ \\
\quad with $\tau{=}1.0$                                                    & $0.80\!\pm\!0.040$ \\
\quad with $\tau{=}1.5$                                                    & $0.43\!\pm\!0.050$ \\
\quad with $M{=}1$ (single-order scoring)                                  & $0.65\!\pm\!0.048$ \\
\quad with $M{=}2$                                                         & $0.72\!\pm\!0.045$ \\
\quad with $M{=}8$                                                         & $0.77\!\pm\!0.042$ \\
\quad with $M{=}16$                                                        & $0.77\!\pm\!0.042$ \\
\quad with $M{=}32$                                                        & $0.77\!\pm\!0.042$ \\
\bottomrule
\end{tabular}
\end{table}

\section{Per-order beam search}\label{app:beam}

Algorithm~\ref{alg:beam} is the beam search of width $B$ that we use in \S\ref{sec:phenomenon:pcfg} and \S\ref{sec:phenomenon:mdlm} to approximate the per-order argmax. The prompt $x_P$ is revealed from the start, and the remaining positions are filled in the order in which they appear in $\sigma$. The search therefore approximates $\arg\max_x\log p_{\sigma'}(x)$ over the completions $x$ of the prompt, where $\sigma'$ reveals the prompt positions first and then follows $\sigma$.

\begin{algorithm}[h]
\caption{Per-order beam search at order $\sigma$.}\label{alg:beam}
\begin{algorithmic}[1]
\Require model $p_\theta$, prompt $x_P$, unmasking order $\sigma\in\mathfrak{S}_T$, beam width $B$
\State Initialize a single beam $b_0$: $x_P$ at the prompt positions, $\texttt{[MASK]}$ elsewhere; set $\log w(b_0)\gets 0$
\State $\mathcal B\gets\{b_0\}$
\For{$t=0,1,\dots,T-1$}
  \State $j\gets\sigma(t)$
  \If{$j$ is a prompt position} \textbf{continue} \EndIf
  \State $\mathcal C\gets\emptyset$
  \For{each beam $b\in\mathcal B$}
    \State Compute log-probabilities $\ell_b\gets\log p_\theta(\cdot\mid b)_j\in\R^{|\V|}$
    \For{each of the top-$B$ tokens $v$ under $\ell_b$}
      \State $b'\gets b$ with position $j$ set to $v$;\ \ $\log w(b')\gets \log w(b) + \ell_b(v)$
      \State $\mathcal C\gets\mathcal C\cup\{b'\}$
    \EndFor
  \EndFor
  \State $\mathcal B\gets$ top-$B$ beams in $\mathcal C$ by $\log w$
\EndFor
\State \Return $\arg\max_{b\in\mathcal B}\log w(b)$
\end{algorithmic}
\end{algorithm}

\paragraph{Implementation.}
We evaluate all beams in one batched model call per step and count one forward pass per beam. We use $B{=}48$ for the PCFG diagnostic and $B{=}96$ for the \mbox{MDLM-OWT} diagnostic.

\paragraph{Beam-width sensitivity.}
Beam search is approximate, so part of the disagreement in \S\ref{sec:phenomenon} could come from search error. To check this, we repeat both diagnostics with twice the beam width and the same prompts, orders and seeds.

\begin{center}\small
\begin{tabular}{lrr}
\toprule
PCFG diagnostic & $B{=}48$ (main text) & $B{=}96$ \\
\midrule
fraction of prompts with $\ge 2$ distinct argmaxes & $0.766$ & $0.773$ \\
mean number of distinct argmaxes per prompt        & $5.78$  & $5.73$  \\
fraction of prompts on which all 16 orders agree    & $0.234$ & $0.227$ \\
mean number of orders that recover the data mode    & $5.77$  & $5.88$  \\
\bottomrule
\end{tabular}
\end{center}

\begin{center}\small
\begin{tabular}{lrr}
\toprule
\mbox{MDLM-OWT} diagnostic & $B{=}96$ (main text) & $B{=}192$ \\
\midrule
mean number of distinct argmaxes per prompt        & $10.17$ & $9.70$ \\
fraction of prompts with $\ge 2$ distinct argmaxes & $1.00$  & $1.00$ \\
mean pairwise Spearman $\rho$ across scoring orders & $0.65$  & $0.57$ \\
\bottomrule
\end{tabular}
\end{center}

On the PCFG, $4.1\%$ of the per-order argmaxes change when we double the beam width, each to a sequence with a higher log-probability under its order, and the statistics change little. Data-mode recovery remains bimodal: no order finds the data mode on $46\%$ of prompts and every order finds it on $17\%$. On \mbox{MDLM-OWT}, every prompt still has at least two distinct argmaxes, and the mean pairwise $\rho$ decreases from $0.65$ to $0.57$. When the two pools are scored together under the same orders, the mean pairwise $\rho$ is $0.705$. In both settings, per-order argmaxes and rankings still disagree at twice the beam width.

\section{Reproduction details}\label{app:repro}

\paragraph{\mbox{MDLM-OWT} checkpoint.}
The 169.6M-parameter MDM of \S\ref{sec:phenomenon:mdlm} is the official release of \citet{sahoo2024mdlm}, hosted on \mbox{HuggingFace} at \texttt{kuleshov-group/mdlm-owt}. It is a 12-layer Diffusion Transformer (\mbox{DiT}) trained on \mbox{OpenWebText} with the substitution (SUBS) parameterization of \citet{sahoo2024mdlm}, vocabulary size $50{,}258$ (\mbox{GPT-2} byte-pair encoding plus a \texttt{[MASK]} token), maximum sequence length $1024$, and time-conditioning disabled. We evaluate the released weights without any fine-tuning. The prompts of \S\ref{sec:phenomenon:mdlm} are drawn from \mbox{WikiText-103} validation lines with more than $64$ words, selected by a seeded shuffle; the sequence length is $T{=}64$.

\paragraph{\mbox{Megascale} data and \mbox{ProteinMPNN}.}
The dataset is the processed release of \citet{tsuboyama2023megascale}, with $\Delta\Delta G$ values and \mbox{AlphaFold} models of the wild types. We keep the WTs that have an \mbox{AlphaFold} model and at least $10$ single substitutions that have a $\Delta\Delta G$ value and the length of the \mbox{AlphaFold} backbone: $337$ of the $479$ WTs ($181$ natural, $146$ designed, $10$ variant backgrounds), with $306{,}501$ mutants. They include all $298$ WTs of the \mbox{Megascale} splits of \mbox{StaB-ddG} \citep{deng2025predicting}, whose \mbox{ProteinMPNN} code we use for scoring. The weights are the published soluble-protein checkpoint \texttt{v\_48\_020} of \citet{dauparas2022proteinmpnn}, with backbone (N, C$_\alpha$, C, O) featurization, $k{=}48$ neighbors, hidden dimension $128$, and $3$ encoder and $3$ decoder layers ($\sim$$1.7$M parameters). We disable the inference-time backbone noise, so the decoding order is the only source of randomness in the score.

\paragraph{Scoring with \mbox{ProteinMPNN}.}
The decoder of \mbox{ProteinMPNN} masks every position that the decoding order $\sigma$ has not yet revealed. One forward pass therefore gives $\log p_\sigma(\mathrm{seq}\mid X)$ for an order $\sigma$ of the $L$ residues, which is Equation~\eqref{eq:po-sigma} with every conditional also conditioned on the backbone $X$. The baseline ``Random $\sigma$ per mutant'' scores each mutant under its own random order, the default of \mbox{ProteinMPNN}'s scoring script \citep{dauparas2022proteinmpnn}. \mbox{\ourmethod{}-rerank} uses $M$ orders $\{\sigma_m\}_{m=1}^{M}$ for each wild type, shared by all of its mutants (Algorithm~\ref{alg:tmu}, as in \mbox{StaB-ddG} \citep{deng2025predicting}), and reports $\hatmu_M(\mathrm{seq}\mid X)=\frac{1}{M}\sum_m\log p_{\sigma_m}(\mathrm{seq}\mid X)$. All methods use the same weights and backbone.

\paragraph{PCFG data.}
The PCFG of \S\ref{sec:phenomenon:pcfg} is a mixture of $16$ topics over sequences of length $T{=}24$ with vocabulary size $|\V|{=}60$. The vocabulary is partitioned into four part-of-speech-like slot types: 8 determiners (DET), 16 adjectives (ADJ), 16 nouns (N), and 20 verbs (V). Each sequence is the slot pattern DET\,ADJ\,N\,V repeated six times.

Generation proceeds in two steps. First, a topic $z\in\{1,\dots,16\}$ is drawn from a near-uniform prior $\propto[1.05,\,\dots,\,0.95]$. Second, given the topic, each position is filled independently from a per-(slot, topic) categorical distribution $p(x_t\mid z,\text{slot}(t))$ obtained as a tempered softmax over slot-specific Gaussian logits. The temperatures are $\mathrm{DET}{=}1.50$, $\mathrm{ADJ}{=}0.85$, $\mathrm{N}{=}0.55$ and $\mathrm{V}{=}0.40$, so that verbs carry most of the topic signal while adjectives admit several competitive choices per topic; the logits are drawn with seed $2027$. The conditional log-probability $\log p_{\mathrm{data}}(x\mid\text{prompt})$ is a log-sum over the $16$ topics. We compute its mode by branch-and-bound, which certifies optimality on all $128$ prompts, and use this mode as the recovery target in Table~\ref{tab:pcfg-recovery}.

\paragraph{PCFG MDM training.}
The PCFG MDM is a $201{,}344$-parameter Transformer with hidden dimension $d{=}88$, $4$ attention heads, $2$ layers, feed-forward dimension $352$ and learned positional embeddings, with \texttt{[MASK]} as an additional vocabulary entry. We train it on the NELBO of \citet{sahoo2024mdlm}: each sequence draws a masking rate $t\sim\mathrm{Unif}(t_{\min},1-t_{\min})$ with $t_{\min}{=}10^{-3}$, masks each position independently with probability $t$, and weights the cross-entropy of the masked positions by $1/t$. The optimizer is \mbox{AdamW} with weight decay $10^{-4}$ and learning rate $3\times 10^{-4}$, batch size $512$, and $200$ epochs over $40{,}000$ training and $4{,}000$ validation sequences. We evaluate the validation NELBO every $5$ epochs with $n_{\mathrm{mc}}{=}8$ masking draws per sequence and use the checkpoint with the lowest value ($46.72$ nats per sequence, at epoch $175$). Training takes about $4$ minutes on a single \mbox{NVIDIA RTX 5090}.

\paragraph{Sudoku data.}
The Sudoku data of \S\ref{sec:sudoku} are $9\times 9$ solved grids encoded as length-$81$ sequences (row-major) over the $|\V|{=}9$ digits. We generate each solved grid by applying random transformations to one fixed solved grid: a relabeling of the digits $\{1,\dots,9\}$, a permutation of the three row bands and of the rows within each band, the same permutations for columns, and a transpose with probability $0.5$. Each permutation is drawn uniformly at random. These transformations map solved grids to solved grids, so every generated grid is a valid solution. The training set has $10{,}000$ such grids and the validation set has $2{,}000$, generated independently.

We obtain each evaluation puzzle from a newly generated solved grid by removing digits one at a time in random order. We keep a removal only if the puzzle still has a unique solution, which we check with a backtracking search that stops at the second solution. We stop when $h$ digits (hints) remain, so every puzzle has exactly one solution, the original grid. If a removal order cannot reach $h$ hints, we try up to three orders and then discard the grid. No evaluation solution appears among the training or validation grids.

\begin{figure}[h]
\centering
\begin{tabular}{cc}
\includegraphics[width=0.45\linewidth]{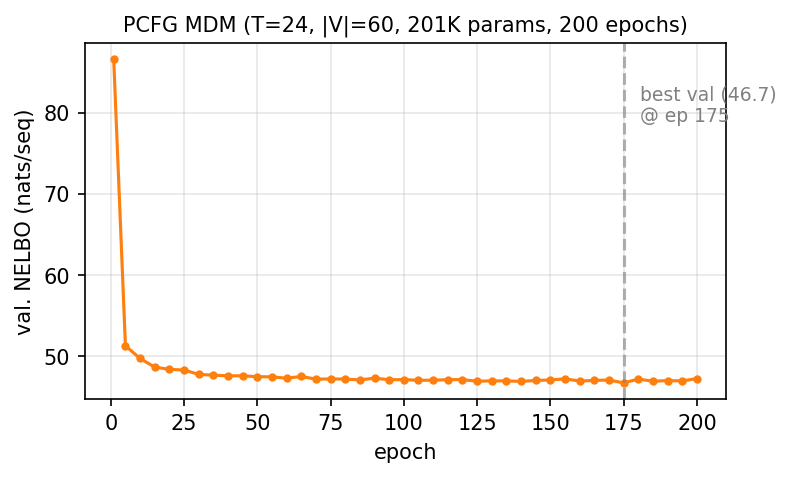} &
\includegraphics[width=0.45\linewidth]{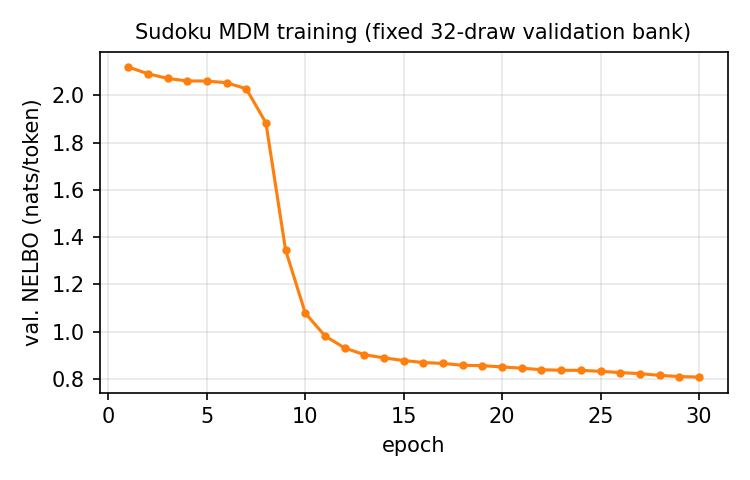}
\end{tabular}
\caption{Validation NELBO across training epochs. \textbf{Left:} PCFG MDM; it drops from $86.6$ nats per sequence at epoch $1$ to its minimum $46.7$ at epoch $175$, and stays within $0.6$ of the minimum from epoch $70$ on. \textbf{Right:} Sudoku MDM; it drops from $2.12$ to $0.81$ nats per token.}
\label{fig:training-curves}
\end{figure}

\paragraph{Sudoku MDM training.}
The Sudoku MDM is an $805{,}120$-parameter Transformer with hidden dimension $d{=}128$, $4$ attention heads, $4$ layers, feed-forward dimension $512$ and no dropout. We train it on the same NELBO as the PCFG MDM, divided by $T{=}81$. The optimizer is \mbox{AdamW} with learning rate $3\times10^{-4}$, weight decay $10^{-2}$, betas $(0.9, 0.95)$, gradient clipping at norm $1$, batch size $128$, and $30$ epochs. The learning rate has a $118$-step linear warmup, then stays constant, and follows a cosine decay to $0.1\times$ its value over the last $20\%$ of the post-warmup steps. We evaluate the validation NELBO after each epoch with the same $32$ masking draws per validation grid, so that the epochs in Figure~\ref{fig:training-curves} are compared on identical masks, and we use the final-epoch checkpoint. Training takes under a minute on a single \mbox{NVIDIA RTX 5090}.

\paragraph{Training curves.}
Figure~\ref{fig:training-curves} shows the validation NELBO (weight $1/t$) of both MDMs during training, per sequence for the PCFG and per token for Sudoku. For a denoiser without time input, the per-sequence NELBO has expectation $\E_x[-\tmu(x)]$ in the limit $t_{\min}\to0$ (\S\ref{sec:setup}). Both curves decrease and then flatten.

Code to reproduce every experiment, including the PCFG generator, the training and evaluation scripts and all random seeds, is available at \url{https://github.com/LDeng0205/order-marginalized-scoring}.

\end{document}